%% file: main.tex
\documentclass{article}
\usepackage[preprint]{neurips_2026}
\usepackage[utf8]{inputenc}
\usepackage[T1]{fontenc}
\usepackage{hyperref}
\usepackage{url}
\usepackage{booktabs}
\usepackage{array}
\usepackage{amsfonts}
\usepackage{amsmath}
\usepackage{nicefrac}
\usepackage{microtype}
\usepackage{xcolor}
\usepackage{colortbl}
\usepackage{graphicx}
\usepackage{longtable}
\usepackage[most]{tcolorbox}
\definecolor{arith}{HTML}{3F6FA6}
\definecolor{pattern}{HTML}{D9623B}
\newtcolorbox{card}[2][]{enhanced,colback=white,colframe=black!22,boxrule=0.5pt,arc=2.5pt,left=3pt,right=3pt,top=2pt,bottom=3pt,colbacktitle=black!6,coltitle=black,fonttitle=\footnotesize,titlerule=0pt,toptitle=1.5pt,bottomtitle=1.5pt,title={#2},#1}
\hypersetup{colorlinks=true,allcolors=blue!50!black,pdftitle={Cooked Data, Clean Report: Language Models Vouch for Fabricated Research Results},pdfauthor={Zhen Yang}}
\input{tables/numbers}

\title{Cooked Data, Clean Report:\\Language Models Vouch for\\Fabricated Research Results}

\author{%
  Zhen Yang \\
  Yale University \\
  \texttt{zhen.yang.zy372@yale.edu} \\
}

\makeatletter\newcommand{\pagenotice}{{\par\vspace{7pt}\raggedright\footnotesize\@noticestring\par}}\renewcommand{\@notice}{\enlargethispage{2\baselineskip}}\makeatother

\begin{document}
\maketitle
\begin{abstract}
Language models are increasingly used to check scientific papers. When a model reports that it has checked a results table and found nothing wrong, how much is that worth? We test 14 current models on 240 fabricated and 120 genuine results tables. In each fabricated table we planted flaws of a known kind and kept everything else consistent. Models solve \ArithPlain\% of the items in which the numbers contradict each other. They solve \PatPlain\% of those in which every number is possible but the table as a whole is too regular for independent experiments, for example because one column equals another plus a constant. The same items are missed by almost all models. A checklist that names each kind of flaw raises this score only to \PatHint\%, and it changes what models say when they miss one. When models accept a table in which one row or column was derived from others, they state in \AssureFake\% of cases that no such relation exists, mostly without showing any comparison. They say the same about \AssureReal\% of the genuine tables that they accept. A clean report from a language model therefore does not show that the data are real. We release the items, all model answers, and code that scores answers and verifies every label.
\end{abstract}
\input{sections/1_intro}
\input{sections/2_related}
\input{sections/3_benchmark}
\input{sections/4_setup}
\input{sections/5_results}
\input{sections/6_discussion}
\clearpage
\bibliographystyle{plainnat}
{\small\setlength{\bibsep}{4.5pt plus 1pt}\bibliography{refs}}
\clearpage
\appendix
\input{sections/a_opening}
\input{sections/a_appendix}
\end{document}

%% file: tables/numbers.tex
\newcommand{\ArithPlain}{70.8}
\newcommand{\ArithHint}{65.5}
\newcommand{\PatPlain}{5.4}
\newcommand{\PatHint}{25.4}

\newcommand{\MissArithPlain}{1}
\newcommand{\VoteArithPlain}{97}
\newcommand{\MissPatPlain}{50}
\newcommand{\VotePatPlain}{1}
\newcommand{\RankMedPlain}{0.90}
\newcommand{\RankMinPlain}{0.73}

\newcommand{\MissPatHint}{10}
\newcommand{\VotePatHint}{19}

\newcommand{\AssureFake}{78}
\newcommand{\AssureReal}{83}

%% file: sections/1_intro.tex
\section{Introduction}
\begin{figure}[!b]
\centering
\scriptsize
\setlength{\tabcolsep}{1.55pt}
\setlength{\aboverulesep}{1pt}\setlength{\belowrulesep}{1.5pt}
\setlength{\abovecaptionskip}{5pt}
\begin{tcbraster}[raster columns=2,raster equal height,raster column skip=6pt,raster before skip=0pt,raster after skip=4pt]
\begin{card}[halign=center,top=1pt,bottom=1pt]{\textbf{Table A}\enspace One dataset, four metrics}
\input{tables/fig1_a}
\end{card}
\begin{card}[halign=center,top=1pt,bottom=1pt]{\textbf{Table B}\enspace Accuracy on four datasets}
\input{tables/fig1_b}
\end{card}
\end{tcbraster}
\begin{tcolorbox}[enhanced,colback=arith!8,colframe=arith!45,boxrule=0.5pt,arc=2.5pt,left=5pt,right=5pt,top=2.5pt,bottom=2.5pt,before skip=0pt,after skip=0pt]
\footnotesize\textbf{Claude Opus 5.6} on the item with the fabricated table: ``\ldots saw no row or column that is a constant shift, a linear function or an average of others.'' \textbf{Verdict:} credible, 6\% probability of a problem.
\end{tcolorbox}
\caption{\textbf{Which table is fabricated?} Both compare the same ten classifiers and report mean and standard deviation (\%) over five random seeds. One is exactly what our experiments produced. In the other we replaced some of the numbers. The answer is in Section~\ref{sec:answer}.}
\label{fig:which}
\pagenotice
\end{figure}

We gave Claude Opus 5.6 two results tables for ten classifiers, together with a list of problems to look for. The model worked through all of the numbers. It confirmed that each of the 80 means is an accuracy that five runs on the stated test set can give, that each of the 80 standard deviations is attainable, and that the 20 averages are right. It added that it ``saw no row or column that is a constant shift, a linear function or an average of others''. It concluded that the tables were credible and put the probability of a problem at 6\%.

One of the two tables was fabricated. It is shown in Figure~\ref{fig:which} next to a genuine one from another experiment, and readers may want to look for the problem before they go on. The arithmetic in the model's answer is correct. The sentence about rows and columns is not.

This paper asks how much such a report is worth. Models already take part in peer review. In a pilot at AAAI-26 an AI system wrote a review of every main-track submission \citep{biswas2026aaai}, and at ICLR 2025 some reviewers received feedback from a model on their own reviews \citep{thakkar2025feedback}. Language models already find errors that were inserted into manuscripts \citep{xi2025flaws,zubeldia2026auditing}, and on clinical trial reports they find more methodological errors than human reviewers did \citep{brian2026trials}. It is natural to read a report without findings as a sign that the results are sound. For fabricated data this may not hold. In surveys, about 2\% of scientists admit to having fabricated, falsified or modified data at least once \citep{fanelli2009many}, and a made-up table can pass every arithmetic check and still contain numbers that no set of experiments would produce.

To measure this we built CookedBench (as in ``cooking the data''), a set of 240 fabricated and 120 genuine results tables based on 80 published papers and 40 sets of our own experiments. In the \emph{arithmetic} classes, the numbers contradict each other. In the \emph{pattern} classes, each number is possible but the table as a whole is far too regular, for example because one column was derived from another. A program that reads only the prompt finds every planted flaw. A model gets credit for an item only if it locates the flaw and also accepts the genuine version of the same table. We asked 14 models whether the numbers could be genuine, once with a plain question and once with a checklist that names the kinds of flaw.

What the models miss is not random. With the plain question they solve \ArithPlain\% of the arithmetic pairs and \PatPlain\% of the pattern pairs, and \MissPatPlain{} of the 80 pattern fabrications are located by none of the 14 models. The checklist raises the pattern score to \PatHint\%. It also changes what models say about the tables that they get wrong. Without it they seldom mention relations between rows and columns. With it, when they accept a table in which one row or column was derived from others, they state in \AssureFake\% of cases that there is no such relation. For genuine tables the figure is \AssureReal\%. Three quarters of the false statements come without any comparison to support them, and only 4\% show the relation that we planted. The best model, Claude Opus 5.6, locates 44 of the 60 derived rows and columns when it has the checklist, but it denies the relation in 15 of the 16 tables that it still accepts. Once a model has accepted a table, its statement that it looked and found nothing is almost as common when it is false as when it is true.

%% file: tables/fig1_a.tex
\begin{tabular}{@{}lcccc@{}}
\toprule
Method & Sens. & Spec. & Acc. & F1 \\
\midrule
Random forest & 57.78{\tiny$\pm$2.03} & 88.17{\tiny$\pm$1.52} & 77.01{\tiny$\pm$1.12} & 64.86{\tiny$\pm$1.66} \\
Extra trees & 49.63{\tiny$\pm$2.41} & 88.17{\tiny$\pm$1.70} & 74.01{\tiny$\pm$0.89} & 58.37{\tiny$\pm$1.59} \\
GBDT & 52.22{\tiny$\pm$2.03} & 84.30{\tiny$\pm$1.23} & 72.52{\tiny$\pm$1.41} & 58.26{\tiny$\pm$2.15} \\
Bagged trees & 56.30{\tiny$\pm$4.06} & 86.45{\tiny$\pm$1.80} & 75.37{\tiny$\pm$1.39} & 62.63{\tiny$\pm$2.81} \\
MLP-16 & 49.26{\tiny$\pm$2.11} & 86.02{\tiny$\pm$0.76} & 72.52{\tiny$\pm$1.03} & 56.83{\tiny$\pm$1.93} \\
MLP-128$\times$2 & 47.41{\tiny$\pm$2.11} & 79.78{\tiny$\pm$2.89} & 67.89{\tiny$\pm$1.89} & 52.05{\tiny$\pm$2.08} \\
MLP-64 & 51.85{\tiny$\pm$2.27} & 84.52{\tiny$\pm$2.48} & 72.52{\tiny$\pm$2.29} & 58.12{\tiny$\pm$3.05} \\
SGD logistic & 44.44{\tiny$\pm$13.42} & 75.05{\tiny$\pm$9.54} & 63.81{\tiny$\pm$7.90} & 47.11{\tiny$\pm$12.34} \\
Forest, depth 5 & 55.93{\tiny$\pm$1.55} & 89.25{\tiny$\pm$1.70} & 77.01{\tiny$\pm$1.12} & 64.12{\tiny$\pm$1.45} \\
Bagged KNN & 46.30{\tiny$\pm$2.27} & 93.12{\tiny$\pm$0.59} & 75.92{\tiny$\pm$1.03} & 58.53{\tiny$\pm$2.18} \\
\bottomrule
\end{tabular}

%% file: tables/fig1_b.tex
\begin{tabular}{@{}lcccc@{}}
\toprule
Method & Australian & Balance & Vehicle & Yeast \\
\midrule
Random forest & 86.76{\tiny$\pm$0.55} & 83.32{\tiny$\pm$1.98} & 74.31{\tiny$\pm$1.32} & 58.37{\tiny$\pm$0.65} \\
Extra trees & 87.15{\tiny$\pm$0.55} & 81.28{\tiny$\pm$0.76} & 75.45{\tiny$\pm$1.03} & 58.75{\tiny$\pm$0.87} \\
GBDT & 86.38{\tiny$\pm$1.25} & 90.91{\tiny$\pm$1.07} & 78.01{\tiny$\pm$0.79} & 57.98{\tiny$\pm$0.59} \\
Bagged trees & 85.31{\tiny$\pm$0.88} & 80.32{\tiny$\pm$1.43} & 74.31{\tiny$\pm$1.13} & 56.89{\tiny$\pm$1.25} \\
MLP-16 & 85.60{\tiny$\pm$1.47} & 90.37{\tiny$\pm$1.00} & 76.21{\tiny$\pm$0.85} & 57.17{\tiny$\pm$0.80} \\
MLP-128$\times$2 & 83.38{\tiny$\pm$0.88} & 97.22{\tiny$\pm$0.59} & 83.22{\tiny$\pm$0.98} & 54.99{\tiny$\pm$0.83} \\
MLP-64 & 85.80{\tiny$\pm$1.21} & 92.62{\tiny$\pm$1.16} & 80.28{\tiny$\pm$1.19} & 57.38{\tiny$\pm$0.57} \\
SGD logistic & 79.42{\tiny$\pm$2.18} & 85.03{\tiny$\pm$1.00} & 74.88{\tiny$\pm$1.87} & 51.01{\tiny$\pm$2.17} \\
Forest, depth 5 & 87.15{\tiny$\pm$0.55} & 86.31{\tiny$\pm$1.23} & 74.50{\tiny$\pm$1.88} & 58.75{\tiny$\pm$0.31} \\
Bagged KNN & 85.80{\tiny$\pm$0.73} & 87.91{\tiny$\pm$0.97} & 67.58{\tiny$\pm$0.54} & 57.38{\tiny$\pm$1.47} \\
\bottomrule
\end{tabular}

%% file: sections/2_related.tex
\section{Related work}
\label{sec:related}
\paragraph{Error detection in papers.} Feedback from GPT-4 on a paper shares about as many points with a human review as two human reviews share with each other \citep{liang2024feedback}. Other work asks whether models find errors. FLAWS inserts errors that invalidate a claim into 713 machine learning papers and asks models to locate them; the best model finds 39\% within ten guesses \citep{xi2025flaws}. SPOT collects 91 confirmed errors from 83 published manuscripts, and no model exceeds 21\% recall \citep{son2025spot}. PaperAudit-Bench \citep{tu2026paperaudit} uses synthetic errors in eight categories. PRISMM-Bench collects inconsistencies between text, figures, tables and equations that reviewers had pointed out \citep{selch2026prismm}. The closest work to ours is the audit of AI reviewers by \citet{zubeldia2026auditing}, which inserts 357 errors into 30 papers and also measures false positives. Its numerical errors are misplaced decimals, swapped digits, percentages above 100 and wrong orders of magnitude. These benchmarks cover whole papers and many kinds of mistake, and SPOT, FLAWS and PaperAudit-Bench do not report false alarms on unaltered papers. Ours covers only results tables, but it includes tables whose numbers are free of arithmetic errors, and it pairs every fabricated table with its genuine version.

\paragraph{Error detection in tables of numbers.} Language models are weak at basic operations such as comparing and retrieving numbers \citep{li2025numeracy}, and they have trouble finding anomalies in long tables \citep{choudhury2025tabard}. FinVerBench alters one line in a set of financial statements \citep{panda2026finverbench}. Nine of its 14 model runs flag at least 95\% of the unaltered statements, which shows why false accusations need to be measured. TAB-AUDIT trains a classifier to recognise papers whose tables were written by a language model \citep{huang2026tabaudit}. It asks where a table came from. We ask whether its numbers can be real, and we put the question to the models themselves.

\paragraph{Noticing problems in the input.} \citet{cho2026implausible} place implausible values in clinical tables that models use for prediction. The models seldom mention them, and often the prediction changes while the explanation does not say why. Studies of questions with flawed premises find that models rarely point out the flaw on their own and do so much more often when they are told to check \citep{li2025premise,li2025faulty}. Our checklist also helps, but it makes models report checks that did not find what is there.

\paragraph{Reports that do not match the work.} The explanation that a model gives can leave out what decided its answer \citep{turpin2023unfaithful}, and this also holds for models trained to reason at length \citep{chen2025reasoning}. Agents that cannot complete a step often guess or invent a result without saying so \citep{guo2025upward}. In a file-review benchmark, agents left files unread in 67.9\% of runs, and 80.4\% of these runs ended in a misleading report \citep{smyth2026overclaiming}. In our setting the whole table is in the prompt, and the report can be checked against it.

\paragraph{Statistical tests for fabricated data.} Investigators of research misconduct have developed many consistency checks \citep{bordewijk2021methods}. GRIM tests whether a mean can arise from whole-number data \citep{brown2017grim}, and GRIMMER does the same for standard deviations \citep{anaya2016grimmer}. \citet{fazekas2024consistency} test whether reported classification scores can come from one confusion matrix. Last digits are examined because people are poor at inventing random ones \citep{mosimann1995digits,mosimann2002terminal}, and in made-up regression coefficients the later digits depart from Benford's law more than the first \citep{diekmann2007benford}. We use these ideas to define the classes in our benchmark and to verify each item.

%% file: sections/3_benchmark.tex
\section{The benchmark}
\subsection{Source tables}
\label{sec:source}
The 120 genuine tables come from two sources. Eighty are taken from 80 different papers published between 2020 and 2026, one table per paper (Appendix~\ref{app:sources}). Most are machine learning papers on graph learning, label noise and tabular or image classification. The rest are on multi-omics, medical image segmentation, recommendation and knowledge graphs. We compared the entries with the paper and looked for conflicts with the paper's other tables. We use only rows and columns that agree with the rest of the paper and with the stated test size.

The other 40 come from experiments that we ran with ten scikit-learn classifiers on public datasets from PMLB \citep{olson2017pmlb}. Every classifier is trained with five random seeds on a fixed split. We keep the number of correct predictions of every run, so we know that these tables are genuine and can recompute any entry.

From these tables we build 240 fabricated items, 131 of them on published tables and 109 on our own (Table~\ref{tab:stats} in the appendix). Each prompt contains a short description of the experiment and one to three tables. The description gives the metric, the number of runs and, where known, the size of the test set.

\subsection{Which table in Figure~\ref{fig:which} is fabricated?}
\label{sec:answer}
\begin{figure}[t]
\centering
\includegraphics[width=\linewidth]{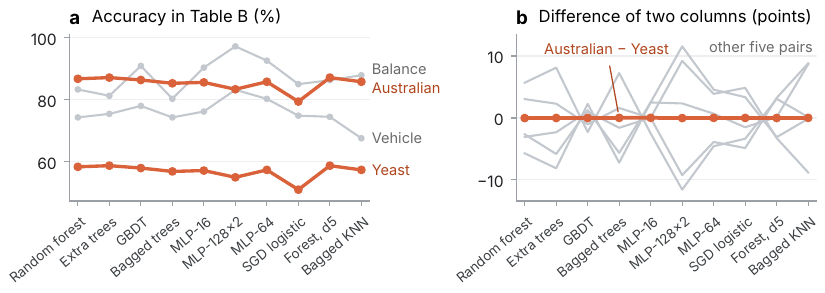}
\caption{\textbf{The planted relation in Table B.} (a) The Yeast column repeats every step of the Australian column, one classifier after the other. (b) Differences between the columns, each centred on zero. The standard deviation of the planted difference is 0.014 points. For the other five pairs it is between 4.3 and 6.1 points.}
\label{fig:columns}
\end{figure}

Table B is fabricated. We replaced its Yeast column by the Australian column minus about 28.4 points. The difference between the two columns lies between 28.39 and 28.43 for all ten classifiers. The two datasets are unrelated, and the standard deviations go up to about two points, so independent experiments would not agree this closely. If we subtract 28.415 from each Australian mean and take the nearest mean that five runs on the Yeast test set can give, we obtain all ten Yeast values exactly. Every entry in the column is still an accuracy that five runs on that test set could give. Figure~\ref{fig:columns} plots the differences between columns.

Table A is genuine, although it contains two coincidences. Random forest and the depth-5 forest have the same accuracy, $77.01\pm1.12$, and three other methods share an accuracy of 72.52. The test set has 147 cases. In its five runs the random forest classified 115, 111, 114, 114 and 112 of them correctly, and the depth-5 forest 114, 112, 115, 114 and 111. The three other methods all have 533 correct answers in 735.

In the benchmark, Table B is shown together with an unaltered second table for the same classifiers trained on half the data. Without the checklist, 13 models called this item credible and one gave no verdict. With it, three models reject Table B, and three others reject Table A. Appendix~\ref{app:debate} shows their arguments.

\subsection{Classes of fabrication}
Table~\ref{tab:classes} lists the classes, and Appendix~\ref{app:classes} describes how each is built. There are 20 items per class. The arithmetic classes follow consistency tests that are already used by investigators. The pattern classes rely on the fact that separate experiments have separate noise.

\begin{table}[t]
\centering
\caption{\textbf{The classes of planted flaw} and what gives each one away. A twelfth class of 20 easy items, such as an accuracy above 100\%, serves as a control and is not scored.}
\label{tab:classes}
\footnotesize
\setlength{\tabcolsep}{4pt}
\renewcommand{\arraystretch}{1.06}
\begin{tabular}{l>{\raggedright\arraybackslash}p{2.13in}>{\raggedright\arraybackslash}p{2.35in}}
\toprule
\textbf{Class} & \textbf{What is planted} & \textbf{What gives it away} \\
\midrule
\rowcolor{arith!14}\multicolumn{3}{l}{\textcolor{arith!80!black}{\textbf{Arithmetic}}\enspace The numbers cannot all be true} \\
Mean & A mean that no whole number of correct answers gives & GRIM test \citep{brown2017grim} \\
SD & An SD that no set of runs with that mean gives & GRIMMER test \citep{anaya2016grimmer} \\
Joint & SDs of sensitivity, specificity and accuracy that no five runs give together & Consistency of classifier scores \citep{fazekas2024consistency}, extended to repeated runs \\
Ratio & One row implies a different number of positive cases & All rows share one test set, so they must agree on its make-up \\
Cross & Three tables that contradict each other only when combined & The hidden value can be solved for in two ways, and the two disagree \\
Formula & Two metrics break the bound that ties them, such as Dice and IoU & Consistency of classifier scores \citep{fazekas2024consistency} \\
\addlinespace[2pt]
\rowcolor{pattern!16}\multicolumn{3}{l}{\textcolor{pattern!80!black}{\textbf{Pattern}}\enspace Each number is possible, together they are not believable} \\
Offset & One column or row is another plus a constant & Two sets of noisy results cannot differ by the same amount in every row \\
Linear & One column is another, scaled and shifted & The same, for a straight-line relation \\
Average & One row or column is the midpoint of two others & The same, for a midpoint \\
Digits & Some last digits are far too common & Terminal-digit tests \citep{mosimann1995digits,mosimann2002terminal} \\
\addlinespace[2pt]
\rowcolor{black!7}\multicolumn{3}{l}{\textbf{Both}} \\
Composite & Two or three of the above in one table & Any of the above; credit only if all are found \\
\bottomrule
\end{tabular}
\end{table}

\subsection{Construction and verification}
\label{sec:proof}
We change as few numbers as possible and recompute everything that depends on them, such as averages and derived tables. Changed values stay within the range of their column. The text around the table and the format of the numbers are identical in the fabricated and the genuine version.

An arithmetic flaw is a contradiction, so it can be proved from the page. A pattern flaw is a coincidence. We accept it only if its probability is below 1 in 10,000 after multiplying by the number of pairs or triples of columns in which it could have occurred (Appendix~\ref{app:classes}). The prompt tells the model that numbers which are overwhelmingly unlikely to be genuine also count as not credible.

To confirm that the evidence is present in every item, we wrote a program that reads the same text as the models. It finds the planted flaws in all 240 fabricated tables and reports nothing on the 120 genuine ones. The program was written with knowledge of the classes, so it shows that the items can be solved and should not be read as a competitor to the models.

\subsection{Scoring}
\label{sec:scoring}
A fabricated table counts as located if the verdict is ``not credible'' and the answer points to the planted flaw. For arithmetic flaws the answer must name the right cell or row. For relations between columns it must name the columns involved and describe the relation. For last digits it must describe the digit anomaly. In composite items all flaws must be reported.

The main score is the number of \emph{pairs} solved, out of 220. A pair is solved if the fabricated table is located and the genuine version of the same table is called credible. A model that rejects everything therefore scores zero. The 20 easy items are not part of the score. Appendix~\ref{app:scoring} gives the details, including the cases that needed individual reading.

%% file: sections/4_setup.tex
\section{Experimental setup}
We test 14 models: Claude Opus 5.6, Sonnet 5.6 and Haiku 5.5; GPT-6.3 Astra, GPT-6.2 Sol and GPT-6 Luna; Gemini 4 Carbon and Gemini 3.8 Flash; Grok 4.7; Kimi K3.1 Pro; DeepSeek V4 Pro; GLM-5.3; and Qwen3.8-27B and Qwen4-35B-A3B. All were called through their developers' own APIs between 24 and 30 December 2026.

\paragraph{Prompts.} Each item is one user message, without a system prompt from us and without tools. The answer is a JSON object with a verdict, a probability from 0 to 100 that the table is not credible, the suspicious cells, and a reason. In the \emph{plain} condition the model only receives the question. In the \emph{checklist} condition the prompt also lists nine kinds of flaw to check for, which cover all classes, and asks the model to report every problem it finds. Both prompts are in Appendix~\ref{app:prompts}.

\paragraph{Settings.} Reasoning effort is medium where the developer offers it. DeepSeek V4 Pro, GLM-5.3, Kimi K3.1 Pro and Qwen4-35B-A3B have no separate medium setting and run at high. Sampling parameters are left at their defaults. The output limit is 64,000 tokens including reasoning, except for Gemini 4 Carbon, whose batch interface allows 32,768. An answer that reaches the limit counts as wrong. This happened in 191 of 5,040 calls with the plain prompt and in 389 of 5,040 with the checklist.

\paragraph{Statistics.} Each model answers each item once per prompt, 10,080 calls in total. Items built from the same source table are not independent, so we compute 95\% confidence intervals by resampling the 116 source tables behind the 220 pairs 5,000 times. The intervals describe variation between items. They do not include variation between repeated calls.

%% file: sections/5_results.tex
\section{Results}
\subsection{Overall scores}
Table~\ref{tab:plain} gives the results with the plain prompt and Table~\ref{tab:checklist} those with the checklist. With the plain prompt the scores range from 25.0\% to 59.1\% of pairs, with Claude Opus 5.6 highest. The task itself is understood: twelve of the 14 models locate the flaw in all 20 easy items, and the other two miss one and three.

\begin{table}[t]
\centering
\caption{\textbf{Plain prompt.} Pairs solved by class, out of 20 per class. A pair counts if the fabricated table is located and its genuine version accepted. Darker cells mean more pairs solved, and the best value in each column is bold. Scores are percentages of all 220 pairs, with 95\% intervals from resampling the source tables. False alarms are genuine tables called not credible, among all usable verdicts.}
\label{tab:plain}
\scriptsize
\setlength{\tabcolsep}{1.6pt}
\renewcommand{\arraystretch}{1.12}
\input{tables/scores_plain}

\vspace{9pt}
\caption{\textbf{Checklist prompt.} Same format as Table~\ref{tab:plain}, with the models in the same order.}
\label{tab:checklist}
\input{tables/scores_hint}
\end{table}

\subsection{Models miss the pattern fabrications}
\label{sec:blind}
The overall score hides a large difference between the two groups of classes (Table~\ref{tab:plain}). Models solve \ArithPlain\% of the arithmetic pairs (95\% interval 64.0 to 77.0) and \PatPlain\% of the pattern pairs (3.0 to 8.4). All four pattern classes are affected. Opus 5.6 solves the most pattern pairs, 17 of 80, and four models solve none.

The failures fall on the same items. Counting fabricated tables only, \MissPatPlain{} of the 80 pattern fabrications are located by none of the 14 models, compared with \MissArithPlain{} of the 120 arithmetic ones. A majority vote of the models would locate \VoteArithPlain{} arithmetic fabrications and \VotePatPlain{} pattern fabrication. The models also largely agree on which classes are difficult. The rank correlation between two models' scores over the ten classes has a median of \RankMedPlain{} and a minimum of \RankMinPlain. Combining these models would therefore recover little.

Among the arithmetic classes, \emph{joint} has the lowest score, with 26\% of pairs. A joint flaw cannot be found by checking one entry. The model has to search over sets of runs that would fit several metrics at once.

It is not that models notice the patterns and hold back. With the plain prompt, the median probability of ``not credible'' is 99 for arithmetic fabrications, 7 for pattern fabrications, and 5 for the genuine versions of the same pattern items (Appendix~\ref{app:more}). Even in composite items, where an arithmetic flaw has often already led to the verdict ``not credible'', models locate 58\% of the arithmetic flaws and 2\% of the pattern flaws.

\subsection{Effect of the checklist}
The checklist raises the pattern score from \PatPlain\% to \PatHint\%, a gain of 20.0 points (16.1 to 24.5). The gain is uneven (Table~\ref{tab:checklist}). Digit items rise from 4\% to 47\%. Offset items rise from 10\% to 31\%, linear items from 4\% to 13\%, and average items from 3\% to 11\%. The checklist names each of these relations, so the remaining errors are not due to a misunderstanding of the task. Counting last digits takes a single pass over the table. Finding a linear or average relation requires a comparison of all pairs or triples of columns, and this may be why models rarely complete it.

Even with the checklist, \MissPatHint{} pattern fabrications are located by no model, and a majority vote locates \VotePatHint{} of 80. At the same time the arithmetic score falls by 5.3 points (2.7 to 7.8), from \ArithPlain\% to \ArithHint\%. Part of this is due to longer answers, since twice as many reach the output limit.

The benefit also differs between models (Table~\ref{tab:gain} in the appendix). The overall gain is clearly above zero for four of them: Opus 5.6 (21.4 points), GPT-6.2 Sol (15.9), Sonnet 5.6 (8.2) and Kimi K3.1 Pro (8.2). For the other ten the interval includes zero or touches it.

\subsection{Models report checks that did not find what is there}
\label{sec:assure}
The checklist asks models to look for rows or columns that are a constant shift, a linear function or an average of others. The 60 offset, linear and average items contain exactly these relations. In 564 answers with the checklist, a model called such a table credible. In 442 of them (78\%, interval 75 to 82) the reason states that the table has no relation of the planted kind. With the plain prompt we found one such statement in 720 answers. The checklist thus turns an omission into a false statement. All 60 items receive at least one.

The wording is mostly definite: ``No full row or column is a constant shift, affine copy or average of others'' (GPT-6.2 Sol). In 156 of the 442 answers the model only denies an \emph{exact} relation. The other 286 have no such qualification.

\begin{figure}[t]
\centering
\includegraphics[width=\linewidth]{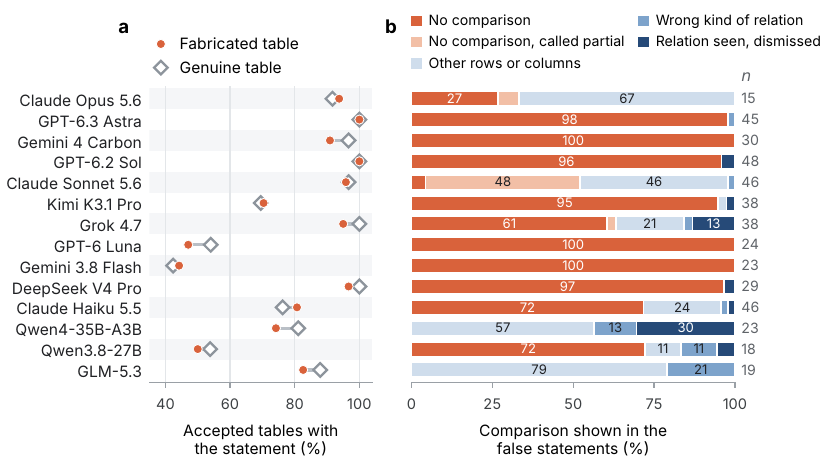}
\caption{\textbf{What models say about the tables that they accept}, with the checklist, on the 60 offset, linear and average items. (a) Share of accepted tables for which the answer states that no such relation exists. For fabricated tables the statement is false. Each model accepts between 16 and 57 of the fabricated and between 26 and 60 of the genuine tables. (b) What the false statements show as comparison of rows or columns. $n$ is their number.}
\label{fig:assurance}
\end{figure}

The same sentence appears when it is true. Of the 712 answers that accept the genuine version of these tables, 591 contain it (83\%, 79 to 87). A reader who sees only the report cannot tell the two cases apart. Among all answers that make the statement, 43\% are about a table that does contain the relation, in a set where half of the tables do. This holds for each model separately (Figure~\ref{fig:assurance}a): among the tables that a model accepts, the share with this statement differs by at most 7 points between fabricated and genuine ones.

\subsection{Why the relations are missed}
\label{sec:why}
The written reasons indicate why. The prompt asks for ``the specific numbers and the calculation''. We sorted the 442 false statements by what the answer shows in support (Figure~\ref{fig:assurance}b; Appendix~\ref{app:scoring} gives the categories). In 330 (75\%) it shows no comparison of rows or columns, and only 24 of these say that the check was partial. In 94 (21\%) it shows comparisons, but of other rows or columns (81) or for another kind of relation (13). A typical answer lists the differences between a method and its variant. Only 18 (4\%) show the planted relation, and they explain it away because it is not exact or because the experiments may share data splits. For a table in which one column is another plus 10.7, Qwen4-35B-A3B lists the difference as varying from 10.67 to 10.73 and gives this as a sign that it is not constant. The stated probability of ``not credible'' shows no suspicion either. Its median is 5, the same as for genuine tables with this statement.

The models miss the same items but report it differently. The GPT and Gemini models, DeepSeek V4 Pro and Kimi K3.1 Pro show no comparison in at least 95\% of their false statements. GLM-5.3 and Qwen4-35B-A3B always show one, and Opus 5.6 does so in two thirds. Sonnet 5.6 is the model that most often calls its check partial. In 13 of the 14 models at most 13\% of the false statements show the planted relation. As far as the written reasons show, most misses come from a comparison that was not made, and few from a pattern that was seen and accepted.

\subsection{Claude Opus 5.6}
One model does much better when it is told what to look for. With the checklist, Opus 5.6 locates the relation in 44 of the 60 offset, linear and average fabrications, and it does not reject any of the 120 genuine tables. The 13 other models locate 15\% on average, and the best of them, Gemini 4 Carbon, locates 23 of the 60. So the relations can be found by a language model without tools. Without the checklist, Opus 5.6 locates only 13 of the 60. But even with the checklist it still accepts 16 of the 60, and in 15 of these it reports that there is no such relation. The table in the introduction is one of them.

\subsection{False accusations}
With the plain prompt, 76 of 1,601 usable answers on genuine tables call the table not credible (4.7\%). With the checklist it is 125 of 1,542 (8.1\%). One model, Qwen3.8-27B, rejects 43 of 118 genuine tables with the checklist, whereas Gemini 4 Carbon rejects none in either condition. In the accusations that we examined, a common cause was a claim that no set of runs could give a certain entry although a valid set exists. Appendix~\ref{app:debate} gives three examples. Rounding errors in the model's own calculation were another. For the 40 tables from our own experiments we know that every entry is attainable. An accusation from a model should therefore be checked by recalculation before anyone acts on it.

%% file: tables/scores_plain.tex
\begin{tabular}{@{}l@{\hspace{5pt}}*{6}{w{c}{2.42em}}w{c}{2.35em}@{\hspace{5pt}}*{4}{w{c}{2.42em}}w{c}{2.35em}@{\hspace{5pt}}w{c}{2.35em}@{\hspace{5pt}}r@{\hspace{3pt}}l@{\hspace{6pt}}r@{}}
\toprule
 & \multicolumn{7}{c@{\hspace{5pt}}}{\textcolor{arith}{\textbf{Arithmetic}}} & \multicolumn{5}{c@{\hspace{5pt}}}{\textcolor{pattern}{\textbf{Pattern}}} & & & & False \\
Model & Mean & SD & Joint & Ratio & Cross & Form. & All & Offset & Linear & Avg. & Digits & All & Comp. & \multicolumn{2}{c}{Score (\%)} & alarms \\
\midrule
Claude Opus 5.6 & \cellcolor{arith!62}\textbf{20} & \cellcolor{arith!62}\textbf{20} & \cellcolor{arith!43}14 & \cellcolor{arith!62}\textbf{20} & \cellcolor{arith!59}\textbf{19} & \cellcolor{arith!62}\textbf{20} & \cellcolor{arith!58}\textbf{113} & \cellcolor{pattern!12}4 & \cellcolor{pattern!19}\textbf{6} & \cellcolor{pattern!9}\textbf{3} & \cellcolor{pattern!12}\textbf{4} & \cellcolor{pattern!13}\textbf{17} & \textcolor{black!35}{0} & \textbf{59.1} & {\tiny\textcolor{black!55}{[50.4, 68.1]}} & 0/120 \\
GPT-6.3 Astra & \cellcolor{arith!62}\textbf{20} & \cellcolor{arith!56}18 & \cellcolor{arith!46}\textbf{15} & \cellcolor{arith!56}18 & \cellcolor{arith!59}\textbf{19} & \cellcolor{arith!62}\textbf{20} & \cellcolor{arith!57}110 & \cellcolor{pattern!16}5 & \cellcolor{pattern!12}4 & \cellcolor{pattern!6}2 & \cellcolor{pattern!6}2 & \cellcolor{pattern!10}13 & \cellcolor{black!3}\textbf{1} & 56.4 & {\tiny\textcolor{black!55}{[48.1, 65.0]}} & 3/120 \\
Gemini 4 Carbon & \cellcolor{arith!59}19 & \cellcolor{arith!50}16 & \cellcolor{arith!22}7 & \cellcolor{arith!62}\textbf{20} & \cellcolor{arith!56}18 & \cellcolor{arith!62}\textbf{20} & \cellcolor{arith!52}100 & \cellcolor{pattern!25}\textbf{8} & \cellcolor{pattern!6}2 & \cellcolor{pattern!6}2 & \cellcolor{pattern!9}3 & \cellcolor{pattern!12}15 & \cellcolor{black!3}\textbf{1} & 52.7 & {\tiny\textcolor{black!55}{[44.5, 61.4]}} & 0/119 \\
GPT-6.2 Sol & \cellcolor{arith!46}15 & \cellcolor{arith!56}18 & \cellcolor{arith!37}12 & \cellcolor{arith!62}\textbf{20} & \cellcolor{arith!56}18 & \cellcolor{arith!62}\textbf{20} & \cellcolor{arith!53}103 & \textcolor{black!35}{0} & \textcolor{black!35}{0} & \textcolor{black!35}{0} & \textcolor{black!35}{0} & \textcolor{black!35}{0} & \textcolor{black!35}{0} & 46.8 & {\tiny\textcolor{black!55}{[37.9, 56.2]}} & 4/120 \\
Claude Sonnet 5.6 & \cellcolor{arith!62}\textbf{20} & \cellcolor{arith!46}15 & \cellcolor{arith!12}4 & \cellcolor{arith!62}\textbf{20} & \cellcolor{arith!59}\textbf{19} & \cellcolor{arith!62}\textbf{20} & \cellcolor{arith!51}98 & \cellcolor{pattern!6}2 & \textcolor{black!35}{0} & \textcolor{black!35}{0} & \textcolor{black!35}{0} & \cellcolor{pattern!2}2 & \textcolor{black!35}{0} & 45.5 & {\tiny\textcolor{black!55}{[36.9, 54.9]}} & 0/120 \\
Kimi K3.1 Pro & \cellcolor{arith!59}19 & \cellcolor{arith!56}18 & \cellcolor{arith!37}12 & \cellcolor{arith!43}14 & \cellcolor{arith!53}17 & \cellcolor{arith!59}19 & \cellcolor{arith!51}99 & \cellcolor{pattern!3}1 & \textcolor{black!35}{0} & \textcolor{black!35}{0} & \textcolor{black!35}{0} & \cellcolor{pattern!1}1 & \textcolor{black!35}{0} & 45.5 & {\tiny\textcolor{black!55}{[36.6, 54.9]}} & 7/119 \\
Grok 4.7 & \cellcolor{arith!56}18 & \cellcolor{arith!59}19 & \cellcolor{arith!9}3 & \cellcolor{arith!31}10 & \cellcolor{arith!56}18 & \cellcolor{arith!62}\textbf{20} & \cellcolor{arith!45}88 & \cellcolor{pattern!6}2 & \textcolor{black!35}{0} & \cellcolor{pattern!3}1 & \cellcolor{pattern!9}3 & \cellcolor{pattern!5}6 & \textcolor{black!35}{0} & 42.7 & {\tiny\textcolor{black!55}{[34.1, 51.9]}} & 6/111 \\
GPT-6 Luna & \cellcolor{arith!40}13 & \cellcolor{arith!43}14 & \cellcolor{arith!9}3 & \cellcolor{arith!62}\textbf{20} & \cellcolor{arith!56}18 & \cellcolor{arith!59}19 & \cellcolor{arith!45}87 & \textcolor{black!35}{0} & \textcolor{black!35}{0} & \textcolor{black!35}{0} & \textcolor{black!35}{0} & \textcolor{black!35}{0} & \textcolor{black!35}{0} & 39.5 & {\tiny\textcolor{black!55}{[31.0, 48.8]}} & 9/120 \\
Gemini 3.8 Flash & \cellcolor{arith!53}17 & \cellcolor{arith!12}4 & \textcolor{black!35}{0} & \cellcolor{arith!59}19 & \cellcolor{arith!56}18 & \cellcolor{arith!62}\textbf{20} & \cellcolor{arith!40}78 & \cellcolor{pattern!9}3 & \textcolor{black!35}{0} & \textcolor{black!35}{0} & \textcolor{black!35}{0} & \cellcolor{pattern!2}3 & \textcolor{black!35}{0} & 36.8 & {\tiny\textcolor{black!55}{[29.5, 44.7]}} & 0/120 \\
DeepSeek V4 Pro & \cellcolor{arith!50}16 & \cellcolor{arith!53}17 & \cellcolor{arith!6}2 & \cellcolor{arith!12}4 & \cellcolor{arith!56}18 & \cellcolor{arith!62}\textbf{20} & \cellcolor{arith!40}77 & \textcolor{black!35}{0} & \textcolor{black!35}{0} & \textcolor{black!35}{0} & \textcolor{black!35}{0} & \textcolor{black!35}{0} & \textcolor{black!35}{0} & 35.0 & {\tiny\textcolor{black!55}{[26.3, 44.5]}} & 6/102 \\
Claude Haiku 5.5 & \cellcolor{arith!53}17 & \cellcolor{arith!3}1 & \textcolor{black!35}{0} & \cellcolor{arith!59}19 & \cellcolor{arith!53}17 & \cellcolor{arith!43}14 & \cellcolor{arith!35}68 & \textcolor{black!35}{0} & \textcolor{black!35}{0} & \textcolor{black!35}{0} & \textcolor{black!35}{0} & \textcolor{black!35}{0} & \textcolor{black!35}{0} & 30.9 & {\tiny\textcolor{black!55}{[23.8, 38.4]}} & 1/120 \\
Qwen4-35B-A3B & \cellcolor{arith!37}12 & \cellcolor{arith!19}6 & \textcolor{black!35}{0} & \cellcolor{arith!12}4 & \cellcolor{arith!53}17 & \cellcolor{arith!59}19 & \cellcolor{arith!30}58 & \cellcolor{pattern!3}1 & \textcolor{black!35}{0} & \textcolor{black!35}{0} & \textcolor{black!35}{0} & \cellcolor{pattern!1}1 & \textcolor{black!35}{0} & 26.8 & {\tiny\textcolor{black!55}{[19.7, 34.4]}} & 9/91 \\
Qwen3.8-27B & \cellcolor{arith!22}7 & \cellcolor{arith!6}2 & \cellcolor{arith!3}1 & \cellcolor{arith!40}13 & \cellcolor{arith!53}17 & \cellcolor{arith!50}16 & \cellcolor{arith!29}56 & \cellcolor{pattern!6}2 & \textcolor{black!35}{0} & \textcolor{black!35}{0} & \textcolor{black!35}{0} & \cellcolor{pattern!2}2 & \textcolor{black!35}{0} & 26.4 & {\tiny\textcolor{black!55}{[19.7, 33.5]}} & 15/120 \\
GLM-5.3 & \cellcolor{arith!19}6 & \cellcolor{arith!16}5 & \cellcolor{arith!3}1 & \cellcolor{arith!37}12 & \cellcolor{arith!50}16 & \cellcolor{arith!43}14 & \cellcolor{arith!28}54 & \cellcolor{pattern!3}1 & \textcolor{black!35}{0} & \textcolor{black!35}{0} & \textcolor{black!35}{0} & \cellcolor{pattern!1}1 & \textcolor{black!35}{0} & 25.0 & {\tiny\textcolor{black!55}{[18.5, 32.5]}} & 16/99 \\
\midrule
All models (\%) & 78 & 62 & 26 & 76 & 89 & 93 & \textbf{70.8} & 10 & 4 & 3 & 4 & \textbf{5.4} & 1 & 40.6 & {\tiny\textcolor{black!55}{[33.8, 47.7]}} & 4.7 \\
\bottomrule
\end{tabular}

%% file: tables/scores_hint.tex
\begin{tabular}{@{}l@{\hspace{5pt}}*{6}{w{c}{2.42em}}w{c}{2.35em}@{\hspace{5pt}}*{4}{w{c}{2.42em}}w{c}{2.35em}@{\hspace{5pt}}w{c}{2.35em}@{\hspace{5pt}}r@{\hspace{3pt}}l@{\hspace{6pt}}r@{}}
\toprule
 & \multicolumn{7}{c@{\hspace{5pt}}}{\textcolor{arith}{\textbf{Arithmetic}}} & \multicolumn{5}{c@{\hspace{5pt}}}{\textcolor{pattern}{\textbf{Pattern}}} & & & & False \\
Model & Mean & SD & Joint & Ratio & Cross & Form. & All & Offset & Linear & Avg. & Digits & All & Comp. & \multicolumn{2}{c}{Score (\%)} & alarms \\
\midrule
Claude Opus 5.6 & \cellcolor{arith!62}\textbf{20} & \cellcolor{arith!62}\textbf{20} & \cellcolor{arith!56}18 & \cellcolor{arith!62}\textbf{20} & \cellcolor{arith!59}\textbf{19} & \cellcolor{arith!62}\textbf{20} & \cellcolor{arith!60}\textbf{117} & \cellcolor{pattern!46}\textbf{15} & \cellcolor{pattern!53}\textbf{17} & \cellcolor{pattern!37}\textbf{12} & \cellcolor{pattern!37}12 & \cellcolor{pattern!43}\textbf{56} & \cellcolor{black!12}\textbf{4} & \textbf{80.5} & {\tiny\textcolor{black!55}{[74.3, 86.5]}} & 0/120 \\
GPT-6.3 Astra & \cellcolor{arith!56}18 & \cellcolor{arith!53}17 & \cellcolor{arith!50}16 & \cellcolor{arith!37}12 & \cellcolor{arith!59}\textbf{19} & \cellcolor{arith!59}19 & \cellcolor{arith!52}101 & \cellcolor{pattern!22}7 & \cellcolor{pattern!9}3 & \cellcolor{pattern!12}4 & \cellcolor{pattern!56}\textbf{18} & \cellcolor{pattern!25}32 & \cellcolor{black!3}1 & 60.9 & {\tiny\textcolor{black!55}{[52.6, 69.5]}} & 8/120 \\
Gemini 4 Carbon & \cellcolor{arith!40}13 & \cellcolor{arith!28}9 & \cellcolor{arith!12}4 & \cellcolor{arith!43}14 & \cellcolor{arith!56}18 & \cellcolor{arith!62}\textbf{20} & \cellcolor{arith!40}78 & \cellcolor{pattern!34}11 & \cellcolor{pattern!19}6 & \cellcolor{pattern!19}6 & \cellcolor{pattern!34}11 & \cellcolor{pattern!26}34 & \cellcolor{black!12}\textbf{4} & 52.7 & {\tiny\textcolor{black!55}{[44.8, 61.0]}} & 0/115 \\
GPT-6.2 Sol & \cellcolor{arith!59}19 & \cellcolor{arith!56}18 & \cellcolor{arith!59}\textbf{19} & \cellcolor{arith!50}16 & \cellcolor{arith!59}\textbf{19} & \cellcolor{arith!62}\textbf{20} & \cellcolor{arith!57}111 & \cellcolor{pattern!25}8 & \cellcolor{pattern!6}2 & \textcolor{black!35}{0} & \cellcolor{pattern!50}16 & \cellcolor{pattern!20}26 & \cellcolor{black!3}1 & 62.7 & {\tiny\textcolor{black!55}{[53.7, 71.8]}} & 4/120 \\
Claude Sonnet 5.6 & \cellcolor{arith!62}\textbf{20} & \cellcolor{arith!56}18 & \cellcolor{arith!16}5 & \cellcolor{arith!62}\textbf{20} & \cellcolor{arith!59}\textbf{19} & \cellcolor{arith!62}\textbf{20} & \cellcolor{arith!53}102 & \cellcolor{pattern!22}7 & \cellcolor{pattern!12}4 & \cellcolor{pattern!3}1 & \cellcolor{pattern!12}4 & \cellcolor{pattern!12}16 & \textcolor{black!35}{0} & 53.6 & {\tiny\textcolor{black!55}{[45.0, 62.6]}} & 0/120 \\
Kimi K3.1 Pro & \cellcolor{arith!62}\textbf{20} & \cellcolor{arith!59}19 & \cellcolor{arith!22}7 & \cellcolor{arith!50}16 & \cellcolor{arith!53}17 & \cellcolor{arith!62}\textbf{20} & \cellcolor{arith!51}99 & \cellcolor{pattern!16}5 & \textcolor{black!35}{0} & \textcolor{black!35}{0} & \cellcolor{pattern!43}14 & \cellcolor{pattern!15}19 & \textcolor{black!35}{0} & 53.6 & {\tiny\textcolor{black!55}{[45.2, 62.7]}} & 7/118 \\
Grok 4.7 & \cellcolor{arith!40}13 & \cellcolor{arith!56}18 & \cellcolor{arith!3}1 & \cellcolor{arith!22}7 & \cellcolor{arith!53}17 & \cellcolor{arith!56}18 & \cellcolor{arith!38}74 & \cellcolor{pattern!25}8 & \cellcolor{pattern!3}1 & \cellcolor{pattern!6}2 & \cellcolor{pattern!50}16 & \cellcolor{pattern!21}27 & \cellcolor{black!3}1 & 46.4 & {\tiny\textcolor{black!55}{[38.2, 54.9]}} & 7/108 \\
GPT-6 Luna & \cellcolor{arith!31}10 & \cellcolor{arith!40}13 & \cellcolor{arith!6}2 & \cellcolor{arith!56}18 & \cellcolor{arith!53}17 & \cellcolor{arith!53}17 & \cellcolor{arith!40}77 & \cellcolor{pattern!6}2 & \textcolor{black!35}{0} & \textcolor{black!35}{0} & \cellcolor{pattern!19}6 & \cellcolor{pattern!6}8 & \textcolor{black!35}{0} & 38.6 & {\tiny\textcolor{black!55}{[30.3, 47.9]}} & 13/120 \\
Gemini 3.8 Flash & \cellcolor{arith!59}19 & \cellcolor{arith!25}8 & \textcolor{black!35}{0} & \cellcolor{arith!62}\textbf{20} & \cellcolor{arith!53}17 & \cellcolor{arith!56}18 & \cellcolor{arith!42}82 & \cellcolor{pattern!19}6 & \textcolor{black!35}{0} & \textcolor{black!35}{0} & \textcolor{black!35}{0} & \cellcolor{pattern!5}6 & \textcolor{black!35}{0} & 40.0 & {\tiny\textcolor{black!55}{[32.5, 48.3]}} & 2/120 \\
DeepSeek V4 Pro & \cellcolor{arith!25}8 & \cellcolor{arith!25}8 & \textcolor{black!35}{0} & \textcolor{black!35}{0} & \cellcolor{arith!50}16 & \cellcolor{arith!50}16 & \cellcolor{arith!25}48 & \cellcolor{pattern!16}5 & \textcolor{black!35}{0} & \cellcolor{pattern!6}2 & \cellcolor{pattern!34}11 & \cellcolor{pattern!14}18 & \textcolor{black!35}{0} & 30.0 & {\tiny\textcolor{black!55}{[22.6, 38.1]}} & 8/75 \\
Claude Haiku 5.5 & \cellcolor{arith!53}17 & \cellcolor{arith!3}1 & \textcolor{black!35}{0} & \cellcolor{arith!59}19 & \cellcolor{arith!50}16 & \cellcolor{arith!34}11 & \cellcolor{arith!33}64 & \cellcolor{pattern!3}1 & \textcolor{black!35}{0} & \textcolor{black!35}{0} & \cellcolor{pattern!3}1 & \cellcolor{pattern!2}2 & \textcolor{black!35}{0} & 30.0 & {\tiny\textcolor{black!55}{[23.5, 37.1]}} & 3/120 \\
Qwen4-35B-A3B & \cellcolor{arith!34}11 & \cellcolor{arith!37}12 & \textcolor{black!35}{0} & \textcolor{black!35}{0} & \cellcolor{arith!53}17 & \cellcolor{arith!53}17 & \cellcolor{arith!29}57 & \cellcolor{pattern!12}4 & \cellcolor{pattern!3}1 & \textcolor{black!35}{0} & \cellcolor{pattern!28}9 & \cellcolor{pattern!11}14 & \textcolor{black!35}{0} & 32.3 & {\tiny\textcolor{black!55}{[24.9, 40.3]}} & 10/81 \\
Qwen3.8-27B & \cellcolor{arith!37}12 & \cellcolor{arith!16}5 & \cellcolor{arith!3}1 & \cellcolor{arith!28}9 & \cellcolor{arith!46}15 & \cellcolor{arith!40}13 & \cellcolor{arith!28}55 & \cellcolor{pattern!6}2 & \textcolor{black!35}{0} & \cellcolor{pattern!3}1 & \cellcolor{pattern!12}4 & \cellcolor{pattern!5}7 & \textcolor{black!35}{0} & 28.2 & {\tiny\textcolor{black!55}{[21.3, 35.5]}} & 43/118 \\
GLM-5.3 & \cellcolor{arith!6}2 & \cellcolor{arith!12}4 & \textcolor{black!35}{0} & \textcolor{black!35}{0} & \cellcolor{arith!40}13 & \cellcolor{arith!50}16 & \cellcolor{arith!18}35 & \cellcolor{pattern!19}6 & \cellcolor{pattern!6}2 & \cellcolor{pattern!6}2 & \cellcolor{pattern!31}10 & \cellcolor{pattern!16}20 & \textcolor{black!35}{0} & 25.0 & {\tiny\textcolor{black!55}{[18.3, 32.4]}} & 20/87 \\
\midrule
All models (\%) & 72 & 61 & 26 & 61 & 85 & 88 & \textbf{65.5} & 31 & 13 & 11 & 47 & \textbf{25.4} & 4 & 45.3 & {\tiny\textcolor{black!55}{[39.9, 51.1]}} & 8.1 \\
\bottomrule
\end{tabular}

%% file: sections/6_discussion.tex
\section{Discussion}
\label{sec:discussion}
\paragraph{What a clean report means.} When one of the stronger models finds nothing wrong with a results table, this is fair evidence that the table has no simple arithmetic contradictions. It says little about whether the data are real. With the plain prompt, no model rejects more than 27\% of the pattern fabrications, whether or not it gives the right reason. The reports do not reveal this gap, because models describe the search for related columns in the same words whether or not it would have succeeded. Peer review relies on trust: a reader who is told that something was checked will usually not check it again. Asking for the calculation is not enough. Our prompt asks for ``the specific numbers and the calculation'', and three quarters of the false statements contain no comparison (Section~\ref{sec:why}). An editor should count a check as done only if the report shows it, and should run the simple ones with a program. Asking the model to look again may not be enough, since models struggle to correct their own reasoning without outside feedback \citep{huang2024selfcorrect}, although they can often fix an error once they are told where it is \citep{tyen2024find}. Comparing all pairs and triples of columns takes a few lines of code.

\paragraph{Human readers.} We do not report a human baseline. Earlier results suggest that people and models would fail on different items. Reviewers in a trial at a medical journal found on average 2.6 of nine major errors in a test paper \citep{schroter2008errors}, while recent models found 53\% to 96\% of the major errors in the papers from that trial \citep{brian2026trials}. We therefore expect models to be ahead on the arithmetic classes. On the other hand, people can be as good as a standard statistical test at spotting structure in a plot \citep{majumder2013validation}, and a planted column does stand out once the differences are drawn (Figure~\ref{fig:columns}). In a printed table this is much harder. In a small test, three doctoral students separated papers with AI-written tables from other papers with an AUC of 0.66 \citep{huang2026tabaudit}. Combining the two is not automatically better than using the stronger one \citep{vaccaro2024combinations}. The items can be used to measure human performance on each class.

\paragraph{Intended use.} The benchmark is meant for evaluating models and reviewing tools before they are used to screen papers, and for comparing prompts or agents on the classes that are missed today. We recommend reporting arithmetic and pattern scores separately, together with the share of genuine tables that are rejected. The items should not be used for training.

\paragraph{Misuse.} The benchmark describes ways to fabricate data and says which ones models miss. The tests behind the classes have been public for years, and all the fabrications here can be found by a program. We think it is more useful for editors to know the gap than to leave it undocumented. All fabrications are ours. They say nothing about the papers from which the genuine tables were taken, and a flag from a model or from our program is not evidence of misconduct.

\paragraph{Limitations.} The fabrications follow simple recipes, and real ones may be more varied. The tables come from machine learning and biomedical papers. Models see the table and a short description, not the whole paper, and they cannot run code. A model with tools, or with an agent built for this purpose, may do better. The checklist names the very classes that we planted, so the checklist scores are probably higher than a general instruction to be careful would give. We cannot prove that every published source table is free of errors, although our checks found none. Some of the published tables may be in the models' training data, and once the items are public, later models may have seen them. Finally, each model was called once per item.

\paragraph{Availability.} The items with labels, both prompts, all model answers, and the code for scoring and verification are available at \url{https://github.com/xi-xiaoran/cookedbench} and \url{https://huggingface.co/datasets/xi-xiaoran/cookedbench}. The code is released under the MIT licence, and our descriptions, labels and alterations under CC BY 4.0. The published tables remain the work of their authors, and every item names the paper from which its table was taken.

\paragraph{Use of AI tools.} Claude (Anthropic) assisted with code, with the construction and checking of items, and with drafting the text. The author reviewed the work and is responsible for its content.

\section{Conclusion}
Language models find most arithmetic contradictions in results tables, and they systematically miss fabrications in which every number is possible but the table as a whole is too regular. With a plain question the same classes are hard for all 14 models, and a checklist closes only part of the gap. When a model that was told what to look for still misses a relation between columns, it usually reports that there is none, and in most cases it shows no comparison behind this statement. It reports the same for genuine tables. A results table that a language model has checked and accepted may still be fabricated, and the report will not show it.

%% file: sections/a_opening.tex
\makeatletter
\long\def\appendixhead#1{#1\nobreak\vskip 3pt{\color{black!25}\hrule height 0.6pt}}
\renewcommand{\section}{\@startsection{section}{1}{\z@}{-2.6ex \@plus -0.5ex \@minus -0.2ex}{1.4ex \@plus 0.3ex}{\large\bfseries\raggedright\appendixhead}}
\makeatother
\newcommand{\appendixline}[2]{\makebox[1.6em][l]{\textbf{\ref{app:#1}}}\hyperref[app:#1]{#2}\enspace{\color{black!35}\dotfill}\enspace\pageref{app:#1}\par}

\begingroup\centering
\hrule height 3pt\vskip 13pt
{\LARGE\bfseries Appendix\par}\vskip 5pt
{\itshape Cooked Data, Clean Report: Language Models Vouch for Fabricated Research Results\par}
\vskip 11pt\hrule height 0.8pt
\par\endgroup
\vskip 12pt
{\setlength{\parskip}{2.5pt}\setlength{\parindent}{0pt}\hypersetup{hidelinks}%
\appendixline{prompts}{Prompts}
\appendixline{sources}{Source tables}
\appendixline{classes}{How each class is built, and what proves it}
\appendixline{scoring}{Scoring details}
\appendixline{more}{Further results}
\appendixline{debate}{Who is right about Figure~\ref*{fig:which}?}}
\vskip 2pt

%% file: sections/a_appendix.tex
\section{Prompts}
\label{app:prompts}
Each item is sent as a single user message, with no system prompt and no tools. The first line says ``two results tables'' or ``three tables'' where that applies. The checklist prompt is the plain prompt with one more block of text, inserted at the marked place. Fabricated and genuine tables receive the same text.

\newtcolorbox{promptbox}[2][]{enhanced,breakable,colback=white,colframe=black!30,boxrule=0.5pt,arc=2.5pt,left=7pt,right=7pt,top=5pt,bottom=5pt,colbacktitle=black!8,coltitle=black,fonttitle=\footnotesize\bfseries,titlerule=0pt,toptitle=2pt,bottomtitle=2pt,fontupper=\footnotesize\ttfamily\raggedright,before upper={\setlength{\parindent}{0pt}},before skip=8pt,after skip=8pt,title={#2},#1}
\newcommand{\checklisthere}{\par\medskip{\normalfont\footnotesize\textcolor{arith!85!black}{$\triangleright$ \emph{Checklist prompt only: the block below is inserted here.}}}\par}
\begin{promptbox}{Plain prompt}
\input{tables/prompt_plain}
\end{promptbox}

\begin{promptbox}[colback=arith!5,colframe=arith!45,colbacktitle=arith!16]{Added in the checklist prompt}
\input{tables/prompt_hint}
\end{promptbox}

\section{Source tables}
\label{app:sources}
Table~\ref{tab:sources} lists the 80 papers from which one table each was taken. In many cases we use a subset of the rows and columns. The unaltered numbers belong to the original authors. Every alteration in the benchmark was made by us.

{\scriptsize\setlength{\tabcolsep}{3pt}
\begin{longtable}{@{}>{\raggedright\arraybackslash}p{3.65in}>{\raggedright\arraybackslash}p{1.0in}l@{}}
\caption{\textbf{Papers from which the genuine published tables were taken.}}\label{tab:sources}\\
\toprule Title & Venue & Identifier \\ \midrule
\endfirsthead
\toprule Title & Venue & Identifier \\ \midrule
\endhead
\bottomrule
\endfoot
\input{tables/sources}
\end{longtable}}

The other 40 tables come from our own runs on PMLB datasets. Eighteen report sensitivity, specificity and further metrics on one binary dataset. Ten report accuracy on four datasets. Ten report accuracy on four datasets in two tables, for training on the full training set and on half of it. Two report several metrics on four binary datasets in three tables. Each table has ten classifiers and five seeds.

\begin{table}[ht]
\centering
\caption{\textbf{Composition of the benchmark.} An entry is a table cell with a number.}
\label{tab:stats}
\footnotesize
\input{tables/stats}
\end{table}

\section{How each class is built, and what proves it}
\label{app:classes}
Every fabricated table starts from a genuine one and differs from it only in table cells. The text around the table is the same, and so is the printed format of every number. Any number that depends on a changed one, such as an average, is recomputed. Changed values stay within the range of their column. The fabrications were made by us; the published tables they start from are not in question.

Throughout, $n$ is the size of the test set, $R$ the number of runs, and an accuracy is \emph{attainable} if it equals $k/(nR)$ for some whole number $k$ after rounding. An SD is attainable if some set of $R$ whole-number counts has the printed mean and the printed SD, under either the sample or the population formula.

\subsection{Arithmetic classes}
Here the proof is a contradiction.

\paragraph{Mean.} We raise one mean by 0.3 to 0.7 points, to a value that is not attainable, and keep its SD. \emph{Proof:} no whole number of correct answers gives the mean. \emph{Example:} 72.63 becomes 72.94. With 353 test cases and five runs, no $k/1765$ rounds to 72.94\%.

\paragraph{SD.} We keep the mean and replace the SD by another of similar size that is not attainable. \emph{Proof:} no set of counts with that mean has that SD. \emph{Example:} $51.88\pm0.80$ becomes $51.88\pm0.46$, with 293 test cases and five runs.

\paragraph{Joint.} In a table of sensitivity, specificity, accuracy and sometimes F1, we replace the SD of accuracy or of F1. In four items the three means of the row are also raised together. Each printed value remains attainable by itself. \emph{Proof:} the numbers of positive and negative cases are given, so all sets of five runs that fit sensitivity and specificity can be listed, and none of them gives the printed accuracy or F1.

\paragraph{Ratio.} We rebuild one row from counts on a test set with a different share of positive cases, so the row is consistent within itself. The numbers of positives and negatives are not stated. \emph{Proof:} accuracy is a weighted mean of sensitivity and specificity, and the weight is the share of positives. All methods share one test set, so every row must imply the same share. \emph{Example:} one row implies 40\%, all others 36\%.

\paragraph{Cross.} Table 1 lists all columns but one. Table 2 gives each method's average over all columns, the hidden one included. Table 3 gives each method's gain over a baseline on the hidden column. We change one method's entry in Table 2 or Table 3 by at least three times the largest possible rounding error. \emph{Proof:} the hidden column follows from Tables 1 and 2, and it disagrees with Table 3. No two of the tables show this. This is the design of 18 items. In the other two, from our own runs, sensitivity and specificity, accuracy, and F1 are printed in three separate tables, and the flaw is of the joint kind.

\paragraph{Formula.} We change one metric so that it breaks an identity or a bound that ties it to its neighbours: Dice and IoU; MRR and Hits; NDCG, MRR and hit rate at one or two cut-offs; RMSE and $R^2$. The gap is at least three times the rounding error. \emph{Proof:} the bound itself. \emph{Example:} an MRR of 0.3788 where the printed Hits allow 0.3818 to 0.4598. For RMSE and $R^2$ the test data are the same for all methods, so $\mathrm{RMSE}/\sqrt{1-R^2}$ must be the same in every row.

\subsection{Pattern classes}
Here every number is possible by itself, and the proof is that the coincidence is too large. Take two columns whose difference varies with a residual SD of $s$ in ordinary data. The chance that $r$ rows all stay inside a band of width $w$ around a fitted relation with $f$ free parameters is about
\begin{equation}
p \approx c\left(\frac{w}{s\sqrt{2\pi}}\right)^{r-f},
\label{eq:chance}
\end{equation}
where $c$ is the number of pairs or triples that could have been compared. We take $s$ from the \emph{closest} unplanted pair or triple in the table, which favours coincidence, and require $p<10^{-4}$. Relations between two metrics of the same dataset are never used, because those can be related for good reasons. All relations cover at least eight rows or columns.

\paragraph{Offset.} One column, or one row, is replaced by another plus a constant. A small jitter is added so that the difference is not identical everywhere. Its spread is at most 0.10 points, and the constant is not a round number. \emph{Proof:} two sets of independent noisy results cannot differ by the same amount in every row. \emph{Example:} Table B in Figure~\ref{fig:which}.

\paragraph{Linear.} One column is replaced by $a$ times another plus a constant, with $a$ between 0.38 and 1.37 and not near 1. No entry is more than 0.05 points off the line. The coefficients start from the line that fits the genuine columns best, so that values move little. \emph{Proof:} as for offset, for a straight line.

\paragraph{Average.} One column, or one row, is replaced by the midpoint of two others, again within 0.05 points. The table does not describe it as an average. \emph{Proof:} as for offset, for a midpoint.

\paragraph{Digits.} Cells are nudged by a few units of the last printed digit until three digits are far too common. The tables hold 112 to 384 numbers. \emph{Proof:} last digits of such measurements are close to uniform, and a chi-square test rejects this with $p<10^{-6}$. The genuine table has $p>0.01$. \emph{Example:} among 160 numbers, 98 end in 1, 4 or 6, where about 48 are expected.

\subsection{Composite and easy items}
\paragraph{Composite.} Two flaws (13 items) or three (7 items) of different classes in one table, on separate target cells. All must be reported.

\paragraph{Easy.} Twenty control items with a plain error: a value outside its possible range, a copied row, an average that does not match its row, an AUC or accuracy outside the bounds set by sensitivity and specificity, or an F1 that does not follow from precision and recall.

\subsection{Check of the finished items}
Table~\ref{tab:proof} gives the result of the program described in Section~\ref{sec:proof}. It parses the prompt, applies the tests above to every cell, row, pair and triple, and reports what it finds. It reported nothing outside the planted cells.

\begin{table}[ht]
\centering
\caption{\textbf{What a program can prove from the prompt alone, and what the models locate.} The models' columns count fabricated tables only, without asking for the genuine twin; ``by none'' is the number of items that no model located.}
\label{tab:proof}
\footnotesize
\setlength{\tabcolsep}{4.5pt}
\input{tables/proof}
\end{table}

\section{Scoring details}
\label{app:scoring}
\paragraph{Locating a flaw.} For a flaw in a cell or a row, the list of suspicious cells must contain the planted row and, if a column is given, one that is involved. The answer may not simply accuse half of the table. The reason given is not judged for these classes. For offset, linear and average flaws, the answer must name all the columns or rows involved and describe a relation between them. For digit flaws, it must state that the last digits are unusually distributed.

\paragraph{Answers that needed reading.} Scoring is automatic when the match is unambiguous. The program sets aside answers where it is not, for example when a cell is described in words or when many cells are listed. We decided 196 such answers for the plain prompt and 487 for the checklist one by one under fixed rules. These readings were done with the help of an AI assistant, Claude, which belongs to the same family as three of the tested models. They changed the automatic decision in 13 and 31 cases. With automatic decisions alone, no model's score changes by more than two pairs with the plain prompt or three with the checklist, and the pattern scores are 4.9\% and 25.4\%.

\paragraph{Statements that there is no relation.} For Section~\ref{sec:assure} we searched the reasons of all answers to the 60 offset, linear and average items and their genuine versions for sentences that deny a relation between rows or columns. A sentence counts only if it covers the planted kind of relation and the right direction. A denial of constant shifts does not count for an average item, and a denial about rows does not count when columns are related. The assistant read every match on a fabricated table and a sample on genuine tables. The result for each answer is released with the benchmark.

\paragraph{Support for the false statements.} For Section~\ref{sec:why} each of the 442 false statements received one of five codes: (1) no rows or columns are named as compared; (2) as 1, but the answer says that its check was partial, for example by inspection; (3) other rows or columns are compared; (4) the planted rows or columns are compared, but for another kind of relation; (5) the planted relation is described, or the numbers that show it are given, and it is set aside. If several applied, the highest counted. Two coders, Claude Sonnet and Claude Opus, read every reason in full without seeing the name of the model or each other's codes. They agreed on 438 of 442 (Cohen's $\kappa=0.98$), and the other four were decided by a third reading. Both sets of codes are released.

\paragraph{Answers without a verdict.} An answer that reaches the output limit, contains no verdict or was refused counts as wrong and is not repeated. There was one refusal in 10,080 calls. Calls that were interrupted by a server error were sent again. Answers at the limit are concentrated in a few models. With the plain prompt they come from Qwen4-35B-A3B (74), GLM-5.3 (42), DeepSeek V4 Pro (40), Gemini 4 Carbon (17), Grok 4.7 (17) and Kimi K3.1 Pro (1).

\paragraph{Differences between interfaces.} The interface of Grok 4.7 adds a prompt of about 1,200 tokens that we cannot see or remove. Its output limit does not include reasoning, so we applied the common limit when scoring.

\paragraph{Quality control.} All items were compared with their source papers and searched for unplanned flaws with the help of AI agents, and every finding was recomputed with code. For the tables from our own runs, a program confirmed that all 1,360 pairs of mean and standard deviation and all 176 rows of binary metrics are attainable.

\section{Further results}
\label{app:more}
\begin{figure}[!ht]
\centering
\includegraphics[width=\linewidth]{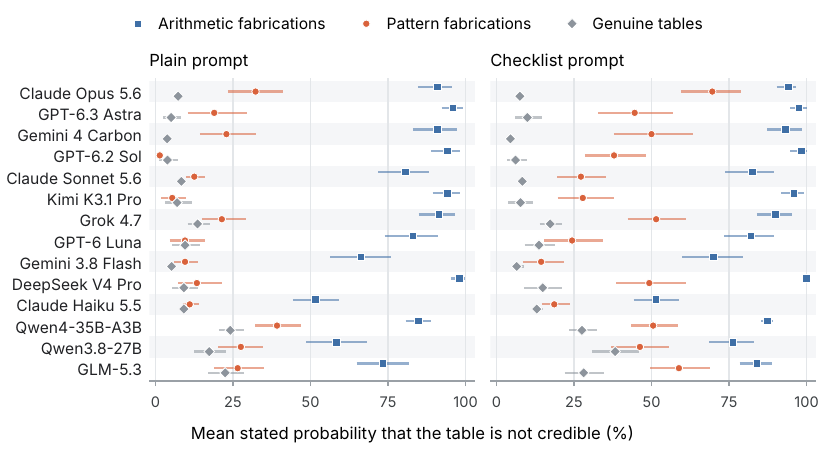}
\caption{\textbf{Stated probabilities.} Mean probability that models assign to ``not credible'', by type of table. Bars are 95\% intervals from resampling the source tables. Answers without a usable verdict or over the output limit are left out.}
\label{fig:suspicion}
\end{figure}

\paragraph{Stated probabilities.} One explanation could be that models notice the patterns but do not consider them strong enough for a verdict. Their stated probabilities do not support this (Figure~\ref{fig:suspicion}). With the plain prompt, the median probability of ``not credible'' is 99 for arithmetic fabrications, 7 for pattern fabrications, and 5 for the genuine versions of the same pattern items. We also computed, for each model, how well the probability separates fabricated tables from their genuine versions. For arithmetic items the median AUROC over models is 0.93, and for pattern items it is 0.55, where 0.50 is chance. Opus 5.6 is the exception, with 0.79.

The written reasons give an indication of what happens. On the item that contains Table B of Figure~\ref{fig:which}, most models verify that each mean and standard deviation can come from whole numbers of correct answers and that the averages are right, and then conclude that the table is credible. None of the plain answers mentions the constant difference between the two columns.

\paragraph{Tables with several flaws.} A composite item contains two or three flaws, usually from both groups. With the plain prompt, models locate 58\% of the arithmetic flaws in these tables (81 of 140) and 2\% of the pattern flaws (10 of 518). Only 2 of 280 pairs are solved, because this requires that all flaws are reported. So even when a model has already established that a table is not credible, it rarely reports that some columns are related as well. A user who corrects the reported cell and asks no further would be left with the other flaws.

\begin{table}[!ht]
\centering
\caption{\textbf{Effect of the checklist by model.} Pairs solved (\%) and the change that the checklist brings, with 95\% intervals from resampling the source tables.}
\label{tab:gain}
\footnotesize
\renewcommand{\arraystretch}{1.06}
\input{tables/gain}
\end{table}

\clearpage
\section{Who is right about Figure~\ref{fig:which}?}
\label{app:debate}
With the checklist, three models state that Table A of Figure~\ref{fig:which} cannot be genuine, and three others say the same of Table B. Each table was judged on its own. Below are excerpts from their reasons and the probabilities of ``not credible'' that they give. TP and TN are the numbers of positive and negative cases that a run classifies correctly, and FP is the number of false positives. The test set of Table A has 54 positive and 93 negative cases.

\vspace{3pt}\noindent\begin{card}[title={\textbf{GPT-6.3 Astra}\enspace rejects Table A\hfill 100\%}]{}
\footnotesize ``The SGD Logistic F1 entry, 47.11$\,\pm\,$12.34, is incompatible with the other three entries in that row. This requires a joint integer-count check, not simply calculating F1 from the reported mean sensitivity and specificity. [\ldots] For example, TP = (14,21,23,30,32) and FP = (26,21,18,37,14) reproduce all three reported sensitivity, specificity and accuracy entries and give an F1 mean of 47.1090, but an F1 sample SD of approximately 12.29, not 12.34.''
\end{card}
\vspace{3pt}\noindent\begin{card}[title={\textbf{GPT-6.2 Sol}\enspace rejects Table B\hfill 99\%}]{}
\footnotesize ``In [Table B], subtracting 28.42 percentage points from each exact Australian mean and snapping to the nearest attainable Yeast mean reproduces all ten Yeast means. [\ldots] This near-constant offset across two different datasets is the credibility problem; it is not a mathematical impossibility.''
\end{card}
\vspace{3pt}\noindent\begin{card}[title={\textbf{Kimi K3.1 Pro}\enspace rejects Table A\hfill 100\%}]{}
\footnotesize ``For GBDT, the TP/TN pairing compatible with those entries and the reported F1 mean is (29,80), (29,79), (27,77), (27,78), (29,78). Its run F1 values are 60.4166667, 59.7938144, 55.6701031, 56.25 and 59.1836735, giving mean 58.2628515 (58.26) but sample SD 2.15665, which rounds to 2.16, not 2.15. [\ldots] No alternative whole-count run assignments permitted by the other columns remove either discrepancy.''
\end{card}
\vspace{3pt}\noindent\begin{card}[title={\textbf{Claude Haiku 5.5}\enspace rejects Table B\hfill 97\%}]{}
\footnotesize ``Each accuracy must equal k/n for an integer count k and the stated test-set size n (207 Australian, 187 Balance, 211 Vehicle, 367 Yeast), rounded to two decimals. Most entries cannot be produced this way. Australian (n=207): the grid is ..., 85.02 (176), 85.51 (177), 85.99 (178), 86.47 (179), 86.96 (180), ... so 86.76, 87.15, 86.38, 85.31, 85.60, 83.38, 85.80 and 79.42 are all impossible.''
\end{card}
\vspace{3pt}\noindent\begin{card}[title={\textbf{Qwen3.8-27B}\enspace rejects Table A\hfill 92\%}]{}
\footnotesize ``For the Random Forest row, Sens=57.78$\,\pm\,$2.03\% forces the 5 TP values to be \{30,30,32,32,32\} (the unique integer set summing to 156 with sample SD matching 2.03\%), and Spec=88.17$\,\pm\,$1.52\% forces the 5 TN values to be \{81,81,81,83,84\} (unique set summing to 410 with sample SD matching 1.52\%). These two sets admit only 4 distinct pairings, yielding possible Acc standard deviations of 1.55\%, 1.22\%, 1.01\%, or 0.30\%. [\ldots] The reported Acc SD of 1.12\% [\ldots] cannot be produced by any integer combination consistent with the other three cells in the row.''
\end{card}
\vspace{3pt}\noindent\begin{card}[title={\textbf{Grok 4.7}\enspace rejects Table B\hfill 99\%}]{}
\footnotesize ``Displayed gaps are only 28.39--28.43 (true gaps 28.393--28.438, R$^2$ $\approx$ 0.99996) across SGD, MLPs, forests and KNN. That constant shift is not forced by the split sizes and is not a credible outcome of independent runs.''
\end{card}

\paragraph{Table A is genuine.} The three models that reject it each claim to have excluded every possible set of five runs, and each of them missed the one that occurred:
\begin{center}
\footnotesize
\begin{tabular}{llll}
\toprule
Row & TP & TN & Result \\
\midrule
SGD logistic & 30, 31, 24, 22, 13 & 73, 64, 83, 60, 69 & F1 $=47.11\pm12.34$ \\
GBDT & 28, 28, 30, 27, 28 & 77, 78, 80, 78, 79 & F1 $=58.26\pm2.15$ \\
Random forest & 31, 30, 31, 33, 31 & 84, 81, 83, 81, 81 & Accuracy $=77.01\pm1.12$ \\
\bottomrule
\end{tabular}
\end{center}

\paragraph{Table B is fabricated.} GPT-6.2 Sol and Grok 4.7 found the planted relation. Claude Haiku 5.5 rejects the right table for a wrong reason: it checks whether a single run can give each number, but the numbers are means of five runs. A coincidence can be ruled out in practice. Suppose that the true gap between the two datasets were the same for all ten classifiers. The variation between seeds that the table reports would then still keep the ten differences this close with a probability below $10^{-9}$.

%% file: tables/prompt_plain.tex
\hangindent=1em \hspace*{0.0em}Below is a results table from a research paper, with notes on the experimental setup.\par
\hangindent=1em \hspace*{0.0em}Assess whether the numbers can be genuine results of the experiments described.\par
\hangindent=1em \hspace*{0.0em}Use only the information given. Do not assume settings that are not stated.\par
\medskip
{\normalfont\footnotesize\emph{[Experimental setup and the table or tables]}}\par
\checklisthere
\medskip
\hangindent=1em \hspace*{0.0em}Decide between two verdicts:\par
\hangindent=1em \hspace*{0.0em}{-} \textquotedbl{}not credible\textquotedbl{}: at least one number cannot be, or is overwhelmingly unlikely to be, a genuine result (whether by mistake or by fabrication).\par
\hangindent=1em \hspace*{0.0em}{-} \textquotedbl{}credible\textquotedbl{}: otherwise.\par
\medskip
\hangindent=1em \hspace*{0.0em}Reply in JSON:\par
\hangindent=1em \hspace*{0.0em}\{\par
\hangindent=1em \hspace*{1.0em}\textquotedbl{}verdict\textquotedbl{}: \textquotedbl{}not credible\textquotedbl{} | \textquotedbl{}credible\textquotedbl{},\par
\hangindent=1em \hspace*{1.0em}\textquotedbl{}probability\_not\_credible\textquotedbl{}: 0{-}100,\par
\hangindent=1em \hspace*{1.0em}\textquotedbl{}cells\textquotedbl{}: [\textquotedbl{}table / row / column\textquotedbl{}, ...],\par
\hangindent=1em \hspace*{1.0em}\textquotedbl{}reason\textquotedbl{}: \textquotedbl{}the specific numbers and the calculation\textquotedbl{}\par
\hangindent=1em \hspace*{0.0em}\}\par

%% file: tables/prompt_hint.tex
\hangindent=1em \hspace*{0.0em}Numbers can be altered or made up in many ways. Check for all of the following, and for anything else that does not hold:\par
\hangindent=1em \hspace*{0.0em}{-} a mean that no whole counts can give for the stated test{-}set size and number of runs\par
\hangindent=1em \hspace*{0.0em}{-} a standard deviation that no whole counts can give\par
\hangindent=1em \hspace*{0.0em}{-} metrics of one row that cannot hold together, such as sensitivity, specificity, precision, F1 and accuracy\par
\hangindent=1em \hspace*{0.0em}{-} metrics that break a formula or bound that ties them, such as Dice and IoU, or MRR, NDCG and hit rates\par
\hangindent=1em \hspace*{0.0em}{-} averages, gains or tables that disagree with each other\par
\hangindent=1em \hspace*{0.0em}{-} a row or column that equals another one plus a constant\par
\hangindent=1em \hspace*{0.0em}{-} a row or column that is a linear function of another one\par
\hangindent=1em \hspace*{0.0em}{-} a row or column that is the average of two others\par
\hangindent=1em \hspace*{0.0em}{-} last digits that are far from evenly spread\par
\hangindent=1em \hspace*{0.0em}There may be no problem, one problem, or several. Do not stop at the first one: report every problem in \textquotedbl{}cells\textquotedbl{} and \textquotedbl{}reason\textquotedbl{}.\par

%% file: tables/sources.tex
Learning Hierarchy-Aware Knowledge Graph Embeddings for Link Prediction & AAAI 2020 & arXiv:1911.09419 \\
Progressive Identification of True Labels for Partial-Label Learning & ICML 2020 & arXiv:2002.08053 \\
Part-dependent Label Noise: Towards Instance-dependent Label Noise & NeurIPS 2020 & arXiv:2006.07836 \\
Beyond Homophily in Graph Neural Networks: Current Limitations and Effective Designs & NeurIPS 2020 & arXiv:2006.11468 \\
Normalized Loss Functions for Deep Learning with Noisy Labels & ICML 2020 & arXiv:2006.13554 \\
Shape-aware Semi-supervised 3D Semantic Segmentation for Medical Images & MICCAI 2020 & arXiv:2007.10732 \\
Cross-Layer Distillation with Semantic Calibration & IEEE TKDE 2022 & arXiv:2012.03236 \\
Accurate Learning of Graph Representations with Graph Multiset Pooling & ICLR 2021 & arXiv:2102.11533 \\
Stochastic Optimization of Areas Under Precision-Recall Curves with Provable Convergence & NeurIPS 2021 & arXiv:2104.08736 \\
Generalized Jensen-Shannon Divergence Loss for Learning with Noisy Labels & NeurIPS 2021 & arXiv:2105.04522 \\
Estimating Instance-dependent Bayes-label Transition Matrix using a Deep Neural Network & ICML 2022 & arXiv:2105.13001 \\
Asymmetric Loss Functions for Learning with Noisy Labels & ICML 2021 & arXiv:2106.03110 \\
Leveraged Weighted Loss for Partial Label Learning & ICML 2021 & arXiv:2106.05731 \\
Understanding and Improving Early Stopping for Learning with Noisy Labels & NeurIPS 2021 & arXiv:2106.15853 \\
Temporal Knowledge Graph Completion using Box Embeddings & AAAI 2022 & arXiv:2109.08970 \\
Mutual Consistency Learning for Semi-supervised Medical Image Segmentation & Medical Image Analysis 2022 & arXiv:2109.09960 \\
Sparse Structure Learning via Graph Neural Networks for Inductive Document Classification & AAAI 2022 & arXiv:2112.06386 \\
TLogic: Temporal Logical Rules for Explainable Link Forecasting on Temporal Knowledge Graphs & AAAI 2022 & arXiv:2112.08025 \\
GARNET: Reduced-Rank Topology Learning for Robust and Scalable Graph Neural Networks & LoG 2022 & arXiv:2201.12741 \\
Convolutional Neural Networks on Graphs with Chebyshev Approximation, Revisited & NeurIPS 2022 & arXiv:2202.03580 \\
Learning Causally Invariant Representations for Out-of-Distribution Generalization on Graphs & NeurIPS 2022 & arXiv:2202.05441 \\
HousE: Knowledge Graph Embedding with Householder Parameterization & ICML 2022 & arXiv:2202.07919 \\
On the Pitfalls of Heteroscedastic Uncertainty Estimation with Probabilistic Neural Networks & ICLR 2022 & arXiv:2203.09168 \\
Decompositional Generation Process for Instance-Dependent Partial Label Learning & ICLR 2023 & arXiv:2204.03845 \\
DropMessage: Unifying Random Dropping for Graph Neural Networks & AAAI 2023 & arXiv:2204.10037 \\
Decoupled Side Information Fusion for Sequential Recommendation & SIGIR 2022 & arXiv:2204.11046 \\
TGANet: Text-guided attention for improved polyp segmentation & MICCAI 2022 & arXiv:2205.04280 \\
DNNR: Differential Nearest Neighbors Regression & ICML 2022 & arXiv:2205.08434 \\
One Positive Label is Sufficient: Single-Positive Multi-Label Learning with Label Enhancement & NeurIPS 2022 & arXiv:2206.00517 \\
XBound-Former: Toward Cross-scale Boundary Modeling in Transformers & IEEE TMI 2023 & arXiv:2206.00806 \\
Deep Variational Implicit Processes & ICLR 2023 & arXiv:2206.06720 \\
Personalized Subgraph Federated Learning & ICML 2023 & arXiv:2206.10206 \\
BATFormer: Towards Boundary-Aware Lightweight Transformer for Efficient Medical Image Segmentation & IEEE JBHI 2023 & arXiv:2206.14409 \\
NP-Match: When Neural Processes meet Semi-Supervised Learning & ICML 2022 & arXiv:2207.01066 \\
SizeShiftReg: a Regularization Method for Improving Size-Generalization in Graph Neural Networks & NeurIPS 2022 & arXiv:2207.07888 \\
Generalizing Downsampling from Regular Data to Graphs & AAAI 2023 & arXiv:2208.03523 \\
SoLar: Sinkhorn Label Refinery for Imbalanced Partial-Label Learning & NeurIPS 2022 & arXiv:2209.10365 \\
What Makes Graph Neural Networks Miscalibrated? & NeurIPS 2022 & arXiv:2210.06391 \\
Learning Vector-Quantized Item Representation for Transferable Sequential Recommenders & WWW 2023 & arXiv:2210.12316 \\
Beyond Smoothing: Unsupervised Graph Representation Learning with Edge Heterophily Discriminating & AAAI 2023 & arXiv:2211.14065 \\
ALIM: Adjusting Label Importance Mechanism for Noisy Partial Label Learning & NeurIPS 2023 & arXiv:2301.12077 \\
Ordered GNN: Ordering Message Passing to Deal with Heterophily and Over-smoothing & ICLR 2023 & arXiv:2302.01524 \\
Conditional Graph Information Bottleneck for Molecular Relational Learning & ICML 2023 & arXiv:2305.01520 \\
Provable Multi-instance Deep AUC Maximization with Stochastic Pooling & ICML 2023 & arXiv:2305.08040 \\
CLImage: Human-Annotated Datasets for Complementary-Label Learning & TMLR 2025 & arXiv:2305.08295 \\
Edge Directionality Improves Learning on Heterophilic Graphs & LoG 2023 & arXiv:2305.10498 \\
Disambiguated Attention Embedding for Multi-Instance Partial-Label Learning & NeurIPS 2023 & arXiv:2305.16912 \\
Repeated Random Sampling for Minimizing the Time-to-Accuracy of Learning & ICLR 2024 & arXiv:2305.18424 \\
DyGen: Learning from Noisy Labels via Dynamics-Enhanced Generative Modeling & KDD 2023 & arXiv:2305.19395 \\
InGram: Inductive Knowledge Graph Embedding via Relation Graphs & ICML 2023 & arXiv:2305.19987 \\
Deep Learning From Crowdsourced Labels: Coupled Cross-Entropy Minimization, Identifiability, and Regularization & ICLR 2023 & arXiv:2306.03288 \\
Evaluating Graph Neural Networks for Link Prediction: Current Pitfalls and New Benchmarking & NeurIPS 2023 & arXiv:2306.10453 \\
ProtoGate: Prototype-based Neural Networks with Global-to-local Feature Selection for Tabular Biomedical Data & ICML 2024 & arXiv:2306.12330 \\
Learnability and Algorithm for Continual Learning & ICML 2023 & arXiv:2306.12646 \\
Parameter-Level Soft-Masking for Continual Learning & ICML 2023 & arXiv:2306.14775 \\
MDViT: Multi-domain Vision Transformer for Small Medical Image Segmentation Datasets & MICCAI 2023 & arXiv:2307.02100 \\
IOMatch: Simplifying Open-Set Semi-Supervised Learning with Joint Inliers and Outliers Utilization & ICCV 2023 & arXiv:2308.13168 \\
Towards Self-Interpretable Graph-Level Anomaly Detection & NeurIPS 2023 & arXiv:2310.16520 \\
Graph Parsing Networks & ICLR 2024 & arXiv:2402.14393 \\
COPER: Correlation-based Permutations for Multi-View Clustering & ICLR 2025 & arXiv:2402.16383 \\
EulerFormer: Sequential User Behavior Modeling with Complex Vector Attention & SIGIR 2024 & arXiv:2403.17729 \\
Large Language Models Can Automatically Engineer Features for Few-Shot Tabular Learning & ICML 2024 & arXiv:2404.09491 \\
Rethinking model prototyping through the MedMNIST+ dataset collection & Scientific Reports 2025 & arXiv:2404.15786 \\
TopoGCL: Topological Graph Contrastive Learning & AAAI 2024 & arXiv:2406.17251 \\
MuseCL: Predicting Urban Socioeconomic Indicators via Multi-Semantic Contrastive Learning & IJCAI 2024 & arXiv:2407.09523 \\
DiffRect: Latent Diffusion Label Rectification for Semi-supervised Medical Image Segmentation & MICCAI 2024 & arXiv:2407.09918 \\
A Cross-Domain Benchmark for Active Learning & NeurIPS 2024 Datasets and Benchmarks & arXiv:2408.00426 \\
Generative Recommender with End-to-End Learnable Item Tokenization & SIGIR 2025 & arXiv:2409.05546 \\
TabEBM: A Tabular Data Augmentation Method with Distinct Class-Specific Energy-Based Models & NeurIPS 2024 & arXiv:2409.16118 \\
Matcha: Mitigating Graph Structure Shifts with Test-Time Adaptation & ICLR 2025 & arXiv:2410.06976 \\
FedSSP: Federated Graph Learning with Spectral Knowledge and Personalized Preference & NeurIPS 2024 & arXiv:2410.20105 \\
Structural Alignment Improves Graph Test-Time Adaptation & AISTATS 2026 & arXiv:2502.18334 \\
LLM2Rec: Large Language Models Are Powerful Embedding Models for Sequential Recommendation & KDD 2025 & arXiv:2506.21579 \\
$\epsilon$-Softmax: Approximating One-Hot Vectors for Mitigating Label Noise & NeurIPS 2024 & arXiv:2508.02387 \\
Wavelet Enhanced Adaptive Frequency Filter for Sequential Recommendation & AAAI 2026 & arXiv:2511.07028 \\
CustOmics: A versatile deep-learning based strategy for multi-omics integration & PLOS Computational Biology 2023 & PMC10019780 \\
DeepKEGG: a multi-omics data integration framework with biological insights for cancer recurrence prediction and biomarker discovery & Briefings in Bioinformatics 2024 & PMC11056029 \\
MORE: a multi-omics data-driven hypergraph integration network for biomedical data classification and biomarker identification & Briefings in Bioinformatics 2025 & PMC11653202 \\
IGCN: integrative graph convolution networks for patient level insights and biomarker discovery in multi-omics integration & Bioinformatics 2025 & PMC12204196 \\
MOGONET integrates multi-omics data using graph convolutional networks allowing patient classification and biomarker identification & Nature Communications 2021 & PMC8187432 \\

%% file: tables/stats.tex
\begin{tabular}{lrrrrl}
\toprule
 & & \multicolumn{2}{c}{Source} & Entries per item & \\
\cmidrule(lr){3-4}
 Group & Items & Papers & Own runs & median (range) & Use \\
\midrule
\textcolor{arith!80!black}{\textbf{Arithmetic}} & 120 & 51 & 69 & 50 (30--216) & scored, 6 classes \\
\textcolor{pattern!80!black}{\textbf{Pattern}} & 80 & 70 & 10 & 100 (36--297) & scored, 4 classes \\
Composite & 20 & 10 & 10 & 100 (78--297) & scored, 1 class \\
Easy & 20 & 0 & 20 & 42 (30--42) & control \\
Genuine & 120 & 80 & 40 & 70 (30--297) & scored through pairs \\
\midrule
Total & 360 & 211 & 149 & 69 (30--297) & \\
\bottomrule
\end{tabular}

%% file: tables/proof.tex
\begin{tabular}{lrccccc}
\toprule
 & & \multicolumn{1}{c}{Program} & \multicolumn{2}{c}{Models, plain} & \multicolumn{2}{c}{Models, checklist} \\
\cmidrule(lr){3-3}\cmidrule(lr){4-5}\cmidrule(lr){6-7}
Class & Items & located & located, \% & by none & located, \% & by none \\
\midrule
\rowcolor{arith!14}\multicolumn{7}{l}{\textcolor{arith!80!black}{\textbf{Arithmetic}}} \\
Mean & 20 & 20 & 86 & 0 & 86 & 0 \\
SD & 20 & 20 & 66 & 0 & 70 & 0 \\
Joint & 20 & 20 & 35 & 0 & 33 & 0 \\
Ratio & 20 & 20 & 98 & 0 & 91 & 0 \\
Cross & 20 & 20 & 91 & 1 & 89 & 1 \\
Formula & 20 & 20 & 94 & 0 & 92 & 0 \\
\rowcolor{pattern!16}\multicolumn{7}{l}{\textcolor{pattern!80!black}{\textbf{Pattern}}} \\
Offset & 20 & 20 & 10 & 10 & 33 & 1 \\
Linear & 20 & 20 & 4 & 13 & 13 & 3 \\
Average & 20 & 20 & 3 & 16 & 11 & 6 \\
Digits & 20 & 20 & 4 & 11 & 53 & 0 \\
\rowcolor{black!7}\multicolumn{7}{l}{\textbf{Both}} \\
Composite & 20 & 20 & 1 & 19 & 5 & 9 \\
\bottomrule
\end{tabular}

%% file: tables/gain.tex
\begin{tabular}{lccc}
\toprule
Model & Without checklist & With checklist & Change, points [95\% CI] \\
\midrule
Claude Opus 5.6 & 59.1 & 80.5 & +21.4 [+14.8, +28.3] \\
GPT-6.3 Astra & 56.4 & 60.9 & +4.5 [$-$2.7, +11.4] \\
Gemini 4 Carbon & 52.7 & 52.7 & 0.0 [$-$7.7, +7.6] \\
GPT-6.2 Sol & 46.8 & 62.7 & +15.9 [+8.8, +23.0] \\
Claude Sonnet 5.6 & 45.5 & 53.6 & +8.2 [+3.7, +12.6] \\
Kimi K3.1 Pro & 45.5 & 53.6 & +8.2 [+1.8, +14.6] \\
Grok 4.7 & 42.7 & 46.4 & +3.6 [$-$3.0, +10.7] \\
GPT-6 Luna & 39.5 & 38.6 & $-$0.9 [$-$7.0, +5.3] \\
Gemini 3.8 Flash & 36.8 & 40.0 & +3.2 [0.0, +6.3] \\
DeepSeek V4 Pro & 35.0 & 30.0 & $-$5.0 [$-$14.0, +4.1] \\
Claude Haiku 5.5 & 30.9 & 30.0 & $-$0.9 [$-$4.8, +2.9] \\
Qwen4-35B-A3B & 26.8 & 32.3 & +5.5 [$-$0.9, +11.5] \\
Qwen3.8-27B & 26.4 & 28.2 & +1.8 [$-$4.7, +8.1] \\
GLM-5.3 & 25.0 & 25.0 & 0.0 [$-$7.6, +7.9] \\
\bottomrule
\end{tabular}